\documentclass{article}

\usepackage{microtype}
\usepackage{graphicx}
\usepackage{subcaption}
\usepackage{booktabs} %

\usepackage{hyperref}

\usepackage[preprint]{icml2026}

\usepackage{amsmath}
\usepackage{amssymb}
\usepackage{mathtools}
\usepackage{amsthm}

\usepackage[capitalize,noabbrev]{cleveref}

\theoremstyle{plain}
\newtheorem{theorem}{Theorem}[section]
\newtheorem{proposition}[theorem]{Proposition}
\newtheorem{example}[theorem]{Example}
\newtheorem{lemma}[theorem]{Lemma}

\theoremstyle{definition}

\theoremstyle{remark}
\newtheorem{remark}[theorem]{Remark}

\usepackage[textsize=tiny]{todonotes}

\usepackage{multirow}
\usepackage{thmtools}
\usepackage{enumitem}

\usepackage{amsmath,amsfonts,bm}

\newcommand{\newterm}[1]{{\bf #1}}

\def\eqref#1{equation~\ref{#1}}

\def\1{\bm{1}}
\newcommand{\train}{\mathcal{D}}

\def\rvg{{\mathbf{g}}}

\def\rvp{{\mathbf{p}}}

\def\rvr{{\mathbf{r}}}

\def\ervg{{\textnormal{g}}}

\def\ervp{{\textnormal{p}}}

\def\ervr{{\textnormal{r}}}

\def\rmA{{\mathbf{A}}}
\def\rmB{{\mathbf{B}}}

\def\rmP{{\mathbf{P}}}

\def\rmR{{\mathbf{R}}}

\def\ermA{{\textnormal{A}}}
\def\ermB{{\textnormal{B}}}

\def\ermP{{\textnormal{P}}}

\def\ermR{{\textnormal{R}}}

\def\vone{{\bm{1}}}

\def\vtheta{{\bm{\theta}}}

\def\vb{{\bm{b}}}

\def\vm{{\bm{m}}}

\def\vq{{\bm{q}}}
\def\vr{{\bm{r}}}

\def\vw{{\bm{w}}}
\def\vx{{\bm{x}}}
\def\vy{{\bm{y}}}
\def\vz{{\bm{z}}}

\def\mA{{\bm{A}}}

\def\mI{{\bm{I}}}
\def\mJ{{\bm{J}}}

\def\mM{{\bm{M}}}

\def\mQ{{\bm{Q}}}
\def\mR{{\bm{R}}}

\def\mW{{\bm{W}}}

\DeclareMathAlphabet{\mathsfit}{\encodingdefault}{\sfdefault}{m}{sl}
\SetMathAlphabet{\mathsfit}{bold}{\encodingdefault}{\sfdefault}{bx}{n}

\def\emQ{{Q}}

\newcommand{\E}{\mathbb{E}}
\newcommand{\Ls}{\mathcal{L}}
\newcommand{\R}{\mathbb{R}}

\newcommand{\vomega}{\bm{\omega}}
\newcommand{\probparams}{{\vomega}}
\newcommand{\probparamdim}{d}
\newcommand{\modelparamdim}{p}
\newcommand{\datasetsize}{N}
\newcommand{\opdim}{q}
\newcommand{\opfun}{F}
\newcommand{\op}[1][\vz]{\opfun(#1)}
\newcommand{\opgrad}{\nabla \opfun}
\newcommand{\constr}{\mathcal{Z}}
\NewDocumentCommand{\VI}{O{\opfun} O{\constr}}{\operatorname{VI}(#1, #2)}
\NewDocumentCommand{\SOL}{O{\opfun} O{\constr}}{\operatorname{SOL}(#1, #2)}
\newcommand{\payoff}{\mA}
\newcommand{\pone}{\vx}
\newcommand{\ptwo}{\vy}
\newcommand{\flow}{\mQ}
\newcommand{\aflow}[1][ij]{\emQ_{#1}}
\newcommand{\outflow}{\vq_{+}}
\newcommand{\inflow}{\vq_{-}}

\newcommand{\stepsize}{\tau}
\newcommand{\acceptparam}{\sigma}
\newcommand{\backtrackparam}{\beta}
\newcommand{\learnrate}{\eta}
\newcommand{\step}{k}
\newcommand{\nextstep}{{\step+1}}
\newcommand{\projconstr}{\Pi_\constr}
\newcommand{\modelparams}{\vtheta}
\newcommand{\model}{\vz_\vtheta}
\newcommand{\prediction}{\model(\probparams)}
\newcommand{\potential}[1][\vz]{f(#1)}
\newcommand{\residual}{\vr}
\newcommand{\ntk}{\bm{\Theta}}
\newcommand{\invntk}{\mW}
\newcommand{\ntklower}{\lambda}
\newcommand{\ntkupper}{\Lambda}
\newcommand{\errorstack}{\mathbf{e}}
\newcommand{\solprodset}{\mathcal{S}}
\newcommand{\lipsconst}{L}
\newcommand{\opbound}{G}
\newcommand{\iteratebound}{R}
\newcommand{\monoconst}{\mu}
\newcommand{\identity}{\mI}
\newcommand{\objloss}{\Ls_{\mathrm{obj}}}

\newcommand{\supplypriceA}{\rmP}
\newcommand{\demandpriceA}{\rmR}
\newcommand{\supplypriceb}{\rvp}
\newcommand{\demandpriceb}{\rvr}
\newcommand{\flowcosta}{g}
\newcommand{\flowcostb}{\rvg}
\newcommand{\asupplypriceA}[1][ij]{\ermP_{#1}}
\newcommand{\asupplypriceb}[1][i]{\ervp_{#1}}
\newcommand{\ademandpriceA}[1][ij]{\ermR_{#1}}
\newcommand{\ademandpriceb}[1][j]{\ervr_{#1}}
\newcommand{\aflowcostb}[1][ij]{\ervg_{#1}}
\newcommand{\supplypricevec}{\bm{\pi}}
\newcommand{\demandpricevec}{\bm{\rho}}
\newcommand{\asupplypricevec}[1][i]{\pi_{#1}}
\newcommand{\ademandpricevec}[1][j]{\rho_{#1}}
\newcommand{\supplyfun}{s}
\newcommand{\demandfun}{d}
\newcommand{\supply}[1][\supplypricevec]{\supplyfun(#1)}
\newcommand{\demand}[1][\demandpricevec]{\demandfun(#1)}
\newcommand{\asupplyfun}[1][i]{\supplyfun_{#1}}
\newcommand{\ademandfun}[1][j]{\demandfun_{#1}}
\newcommand{\aflowcost}[1][ij]{\gamma_{#1}}
\newcommand{\flowfun}[1][\supplypricevec,\demandpricevec]{\flow(#1)}
\newcommand{\natres}{r^{\mathbf{nat}}_\constr}
\newcommand{\natmap}{\opfun^{\mathbf{nat}}_\constr}
\newcommand{\backtrack}{t}
\newcommand{\opstack}{\mathbf{F}}
\newcommand{\predictionstack}{\mathbf{z}}
\newcommand{\lookaheadpt}{\vy}
\newcommand{\pt}{\vz}
\newcommand{\interpolatedpt}{\bar{\pt}}
\newcommand{\interpolatedstack}{\bar{\predictionstack}}
\newcommand{\weight}{w}
\newcommand{\weightlower}{\nu}
\newcommand{\weightstack}{\vw}
\newcommand{\mask}{\vm}
\newcommand{\maskset}{\mathcal{M}}

\newcommand{\trainsteps}{K}
\newcommand{\subspace}{T}

\icmltitlerunning{Learning to Solve Non-Potential Variational Inequalities}

\begin{document}

\twocolumn[
  \icmltitle{Learning to Solve Non-Potential Variational Inequalities with Amortized Extragradient}

  \icmlsetsymbol{equal}{*}

  \begin{icmlauthorlist}
    \icmlauthor{Benjamin Hudson}{mila,udem}
    \icmlauthor{Rui Yao}{technion}
    \icmlauthor{Kenan Zhang}{epfl}
    \icmlauthor{Laurent Charlin}{mila,udem,hec}
    \icmlauthor{Emma Frejinger}{mila,udem}
  \end{icmlauthorlist}

  \icmlaffiliation{mila}{Mila -- Quebec Artificial Intelligence Institute}
  \icmlaffiliation{udem}{Universit\'{e} de Montr\'{e}al}
  \icmlaffiliation{hec}{HEC Montr\'{e}al}
  \icmlaffiliation{technion}{Technion -- Israel Institute of Technology}
  \icmlaffiliation{epfl}{\'{E}cole Polytechnique F\'{e}d\'{e}rale de Lausanne (EPFL)}

  \icmlcorrespondingauthor{Benjamin Hudson}{ben.hudson@mila.quebec}

  \icmlkeywords{Machine Learning, ICML}

  \vskip 0.3in
]

\printAffiliationsAndNotice{}  %

\begin{abstract}
Non-potential variational inequalities (VIs) model equilibria in multi-agent systems where agents pursue heterogeneous objectives, such as energy markets, online auctions, and transportation networks.
Designing such systems requires computing equilibria under different parameters, which quickly becomes prohibitively expensive with existing VI solvers.
Amortized optimization offers a solution, yet existing approaches struggle on these problems: a rotational component in the VI operator Jacobian means there is no underlying scalar objective (i.e.,~potential) to descend.
We propose AmortizedEG, which uses gradient descent to train a model mapping problem parameters directly to equilibria.
Model predictions provably converge to solutions of any fixed set of monotone Lipschitz VIs.
In random zero-sum games, a model trained using our method achieves a lower natural residual than the same model trained by gradient descent on the Nikaido--Isoda gap (NashConv) and, using a softmax projection, also a lower gap. In spatial price equilibria, the accuracy of self-supervised amortized optimization degrades as the rotational component of the operator Jacobian strengthens, while our method remains accurate, and using its predictions to warm-start a classical solver is faster than solving from cold.

\end{abstract}

\section{Introduction}
Designing robust shared systems grows increasingly relevant, given a rising number of autonomous agents participating in such systems, for example energy markets, online auctions, and transportation networks.
Such design problems often require computing the system's stationary points (equilibria) under many candidate designs~\citep[e.g.,][]{li_end--end_2020,liu_inducing_2022,thoma_deep_2026}.
Because agents pursue heterogeneous objectives, these equilibria generally do not minimize any single objective.
Non-potential variational inequalities (VIs) generalize convex optimization to this setting~\citep{facchinei_finite-dimensional_2004}, but solving them repeatedly can quickly become computationally prohibitive.

In constrained optimization, replacing iterative solvers with learned surrogates has proven an effective way to reduce this computational cost~\citep[e.g.,][]{dumouchelle_neur2sp_2022, larsen2024fast}.
Indeed, amortized optimization~\citep{chen_learning_2022,amos_tutorial_2023} has learned to solve increasingly challenging problems, including those with non-convex objectives and constraints~\citep[e.g.,][]{saravanos_learning--optimize_2026,chzhen_improving_2026}.
However, non-potential VIs require specialized solution techniques, and we demonstrate that naively extending amortized optimization to VIs can fail to converge.

VIs arise as training problems in deep learning, notably in reinforcement learning~\citep[e.g.,][]{tsitsiklis_analysis_1997,bertsekas_projected_2009,cai_neural_2019} and adversarial learning~\citep[e.g.,][]{mescheder_which_2018,mescheder_numerics_2018,gidel_variational_2020}, where gradient descent is known to struggle; they have also been studied under a more general lens~\citep[e.g.,][]{flokas_solving_2021,mladenovic_generalized_2021, sakos_exploiting_2023,dx27_solving_2025}.
Our setting can be seen as a meta-learning counterpart: we train a model that solves a distribution of VIs, and so inherit many of the same challenges.

Learning to predict Nash equilibria in normal- and extensive-form games has also been addressed~\citep{duan_is_2023,duan_are_2023,marris_turbocharging_2023,liu_nfgtransformer_2024}, but these methods cannot easily model some realistic multi-agent systems, such as networks with infinite, infinitesimal players.
VIs can model such systems, but no amortized solution methods for VIs with convergence guarantees exist.

As a first step to closing this gap, we propose AmortizedEG, a training algorithm that can be seen as amortizing a VI solver: it trains a model to map problem parameters directly to equilibria.
The model predictions provably converge to the solutions of any fixed set of monotone Lipschitz VIs, including non-potential ones.
We demonstrate our approach by training models to predict solutions to VIs representing zero-sum games and spatial price equilibria.

\section{Preliminaries}
VIs can be divided into infinite-dimensional problems, which describe solutions in terms of functions constrained by partial differential equations~\citep{kinderlehrer_introduction_2000}, and finite-dimensional ones, whose solutions represent equilibria described by finitely many variables~\citep{facchinei_finite-dimensional_2004}.
The latter are the focus of our work: given a non-empty, closed, and convex feasible set $\constr \subseteq \R^\opdim$ and an \newterm{operator}
$\opfun : \constr \to \R^\opdim$, the finite-dimensional variational inequality problem
$\VI$ is to find a point $\vz^{*} \in \constr$ such that
\begin{equation}\label{eqn:vi_sol_def}
    \langle \op[\vz^{*}],\, \vz - \vz^{*} \rangle \geq 0
    \qquad \forall\, \vz \in \constr.
\end{equation}
We denote the set of point(s) satisfying this condition $\SOL$.
We focus on VIs with \newterm{monotone} Lipschitz operators.
Specifically, the operator is $\monoconst$-strongly monotone if there exists $\monoconst > 0$ such that
\[
\langle \op-\op[\vz^\prime], \vz-\vz^\prime\rangle \geq \monoconst\|\vz-\vz^\prime\|^2\quad\forall\, \vz,\vz^\prime \in \constr,
\]
and merely monotone when $\monoconst=0$. It is $L$-Lipschitz when there exists $L\geq 0$ such that
\[
\|\op-\op[\vz^\prime]\|\leq L \|\vz-\vz^\prime\|\quad\forall\, \vz,\vz^\prime \in \constr.
\]
For an affine operator $\op=\mA\vz+\vb$, it is monotone if and only if $\mA$ is positive semidefinite (PSD) and strongly monotone when $\mA$ is positive definite,
and the Lipschitz constant $\lipsconst$ is given by the spectral norm of $\mA$, $\lipsconst=\|\mA\|_2$.

A VI is said to be \newterm{potential} if there exists a scalar-valued function $\potential$ such that
\[
\op=\nabla \potential.
\]
\Cref{eqn:vi_sol_def} becomes the first-order optimality condition of the constrained optimization problem
\[
\min_{\vz\in \constr} \potential.
\]
For continuously differentiable operators, this condition is equivalent to the symmetry of the operator Jacobian $\opgrad$.
Separate the operator Jacobian into symmetric and rotational (asymmetric) components,
\[
\opgrad
= \underbrace{\tfrac{1}{2}\left(\opgrad + \opgrad^{\top}\right)}_{\text{symmetric}}
+ \underbrace{\tfrac{1}{2}\left(\opgrad - \opgrad^{\top}\right)}_{\text{rotational (asymmetric)}}.
\]
Then the VI is potential when the rotational component is zero.
Conversely, the VI is \newterm{non-potential} when the rotational component is non-zero, in which case no such $\potential$ exists.
To better illustrate the above properties, we present two common non-potential VI problems below.
\begin{example}[Zero-sum game]\label{ex:zero_sum}
    A zero-sum game is typically defined as a min-max problem,
\[
\min_{\pone \in \Delta^m}\max_{\ptwo \in \Delta^n} \pone^\top \payoff \ptwo,
\]
where $\payoff \in \R^{m\times n}$ is the payoff matrix and $\pone,\ptwo$ are the player strategies constrained to the probability simplices $\Delta^m$ and $\Delta^n$, respectively.
The equilibrium condition is characterized by two VIs:
\begin{align*}
    \langle \payoff\ptwo^*, \pone - \pone^* \rangle \geq 0, \quad \pone \in \Delta^m,\\
    \langle - \payoff^\top\pone^*, \ptwo - \ptwo^* \rangle \geq 0, \quad \ptwo \in \Delta^n.
\end{align*}
To reformulate the equilibrium into the form in \Cref{eqn:vi_sol_def}, let $\vz=(\pone,\ \ptwo)$ and  $\constr= \Delta^m\times \Delta^n$. The operator is thus given by
\[
\op=\begin{bmatrix}
    \phantom{-}\nabla_\pone \pone^\top \payoff\ptwo\\
    -\nabla_\ptwo \pone^\top \payoff \ptwo
\end{bmatrix}=\begin{bmatrix}
    \phantom{-}0&\payoff\\-\payoff^\top&0
\end{bmatrix}\vz.
\]
\end{example}

The VI of a zero-sum game is non-potential monotone because $\op$ is affine with a PSD matrix for all $\payoff$ but $\opgrad$ is asymmetric. In fact, it represents the most extreme non-potential case, where two agents have directly opposing objectives. In general, VIs can model systems with more than two agents and a mix of shared, opposing, and unrelated payoffs, as shown in the second example of spatial price equilibrium.

\begin{example}[Spatial price equilibrium]\label{ex:spe}
Consider $m$ producers and $n$ consumers, connected by $m\times n$ transportation routes for the exchange of a single commodity. The producers set supply prices $\supplypricevec \in \R^m$, resulting in a supplied quantity $\asupplyfun(\supplypricevec)$ for $i \in \{1,\dots,m\}$, depending on the prices of all producers. Likewise, consumers set demand prices $\demandpricevec \in \R^n$, inducing demands $\ademandfun(\demandpricevec)$ for $j \in \{1,\dots,n\}$.
The shipper on route $(i,j)$ buys a quantity $\aflow$ at the supply price $\asupplypricevec[i]$ and sells at the demand price $\ademandpricevec[j]$, such that the route breaks even given the strictly increasing per-unit transportation cost $\aflowcost(\aflow)$:
\[
\asupplypricevec[i]+\aflowcost(\aflow)
\begin{cases}
=\ademandpricevec&\text{if }\aflow>0,\\
\geq\ademandpricevec&\text{otherwise}.
\end{cases}
\]
We collect the shipments into a matrix $\flow\in\R^{m\times n}_+$, so that $\outflow=\flow\vone$ and $\inflow=\flow^\top\vone$ are the total shipments leaving each producer and arriving at each consumer, respectively.
At equilibrium, for all $(\supplypricevec,\demandpricevec)$,
\[
    \left(\supply[\supplypricevec^*]-\outflow^*\right)^\top(\supplypricevec-\supplypricevec^*)+\left(\inflow^*-\demand[\demandpricevec^*]\right)^\top(\demandpricevec-\demandpricevec^*)\geq 0,
\]
where the shipments $\flow^*=\flowfun[\supplypricevec^*,\demandpricevec^*]$ are uniquely determined by the prices because each $\aflowcost$ is strictly increasing. Since the prices are unconstrained, this holds exactly when every market clears: $\supply[\supplypricevec^*]=\outflow^*$ and $\demand[\demandpricevec^*]=\inflow^*$.
The formulation allows for negative prices, which can occur in energy markets~\citep{seel_plentiful_2021}.
With $\pt=(\supplypricevec,\demandpricevec)$ and $\constr=\R^{m+n}$, the operator in \Cref{eqn:vi_sol_def} becomes
\[
    \op=\begin{bmatrix}
        \supply-\outflow\\
        \inflow-\demand
    \end{bmatrix},
\]
where $\flow=\flowfun$.
The operator is potential exactly when the Jacobians of $\supply$ and $\demand$ are symmetric.

Requiring a potential operator precludes more realistic modelling of multiple commodities, transportation modes, or classes of competition~\citep{nagurney_spatial_1999}.
For instance, suppose consumer $j$ is a storage facility participating in an energy market. Its willingness to pay (i.e.,~demand price) is highest when consumption is low and energy can be bought cheaply, so $\partial\ademandfun/\partial\ademandpricevec[i]<0$ for an inelastic consumer $i$. The converse does not hold: consumer $i$ is largely insensitive to the storage facility's price, so $\partial\ademandfun[i]/\partial\ademandpricevec\approx 0$. The Jacobian of $\demand$ is therefore asymmetric, and $\opfun$ is non-potential. Such non-potential spatial price equilibria are increasingly relevant as the electricity grid becomes more complex.
\end{example}

\subsection{Solution algorithms for VIs}
One classic approach for solving VIs is the projection method, which, starting from an initial solution $\pt^1 \in \constr$, iterates
\begin{align}\label{eqn:projection_method}
\vz^\nextstep \gets \projconstr\left(\vz^\step - \stepsize \op[\vz^\step]\right),&&k=1,\dots,\trainsteps
\end{align}
where $\projconstr$ is a projection onto $\constr$ and $\stepsize$ is a step size. It is equivalent to projected gradient descent on $\potential$ when $\VI$ is potential.
If $\op$ is $\monoconst$-strongly monotone and $\lipsconst$-Lipschitz, \cref{eqn:projection_method} is guaranteed to converge under suitable step sizes.
Specialized algorithms have been developed to relax these assumptions; one of these is the extragradient method~\citep{korpelevich_extragradient_1976}:
\begin{equation}
\begin{aligned}
    \lookaheadpt^\step&\gets\projconstr\left(\pt^\step-\stepsize\opfun(\pt^\step)\right)\\
    \pt^\nextstep&\gets\projconstr\left(\pt^\step-\stepsize\opfun(\lookaheadpt^\step)\right).
\end{aligned}
\end{equation}
It only requires $\opfun$ to be monotone and $\lipsconst$-Lipschitz, such that $\stepsize < 1/\lipsconst$ guarantees convergence.
Several variants of extragradient do not require the knowledge of $\lipsconst$. For instance,  the hyperplane projection algorithm (\cref{alg:hpp_algo}) computes a lookahead $\lookaheadpt$ with some step size $\stepsize>0$, then uses back-tracking line search  (\cref{alg:linesearch}) to find an intermediate point $\interpolatedpt$ whose associated hyperplane separates the current iterate $\pt$ from the solution set $\SOL$:
\begin{equation}\label{eqn:separating_hyperplane}
\langle\opfun(\interpolatedpt^\step),\interpolatedpt^\step-\pt^*\rangle\geq 0 > \langle\opfun(\interpolatedpt^\step),\interpolatedpt^\step-\pt^\step\rangle.
\end{equation}
The algorithm then takes a weighted step toward the separating hyperplane, followed by projection onto $\constr$. An optional relaxation parameter $\learnrate\in(0, 1]$ is further introduced to scale the weight $\weight$, so to allow for a partial step.

\begin{algorithm}
\caption{Hyperplane projection algorithm~\citep{iusem_variant_1997}}\label{alg:hpp_algo}
\begin{algorithmic}[1]
\REQUIRE Initial point $\pt^1$, lookahead step size $\stepsize$.
\FOR{$\step=1,\ldots,\trainsteps$}
    \STATE If $\pt \in \SOL$, stop.
    \STATE $\lookaheadpt
        \gets
        \projconstr\left(\pt-\stepsize \opfun(\pt)\right)$
    \STATE $\interpolatedpt \gets \operatorname{LineSearch}(\pt,\lookaheadpt,\opfun)$
    \STATE $\weight\gets \frac{\langle\opfun(\interpolatedpt),\pt-\interpolatedpt\rangle}{\|\opfun(\interpolatedpt)\|^2}$
    \STATE $\pt \gets \projconstr\left(\pt-\learnrate\weight\opfun(\interpolatedpt)\right)$
\ENDFOR
\end{algorithmic}
\end{algorithm}

\begin{algorithm}
\caption{Back-tracking line search}
\label{alg:linesearch}
\begin{algorithmic}[1]
\REQUIRE Points $\pt,\lookaheadpt$, operator $\opfun$, lookahead step $\stepsize$, backtracking factor $\backtrackparam>1$, acceptance parameter $\acceptparam\in (0,1)$.
\STATE \textbf{procedure} $\operatorname{LineSearch}(\pt, \lookaheadpt,\opfun)$
        \STATE $i \gets 0$
        \REPEAT
            \STATE $\backtrack\gets\backtrackparam^{-i}$
            \STATE $\interpolatedpt\gets \pt-\backtrack(\pt-\lookaheadpt)$
            \STATE $i\gets i+1$
        \UNTIL{$\langle\opfun(\interpolatedpt), \pt-\lookaheadpt\rangle \ge \frac{\acceptparam}{\stepsize}\|\pt-\lookaheadpt\|^2$}
        \STATE \textbf{return} $\interpolatedpt$
\STATE \textbf{end procedure}
\end{algorithmic}
\end{algorithm}

There are also algorithms that leverage the operator Jacobian directly (e.g.,~Newton-type methods), though evaluating the operator Jacobian is in general computationally challenging and expensive,
limiting their applicability.

\subsection{Self-supervised amortized optimization}
As noted in the introduction, gradient descent may struggle to converge on non-potential training problems. In this section, we show that this limitation also affects amortized optimization.

Fully amortized optimization replaces the solution algorithm with a learned model mapping problem parameters directly to optimal solutions~\citep{amos_tutorial_2023}. Self-supervised, or objective-based, approaches train the model such that its predictions $\prediction$ minimize the expectation of the objective $f(\vz;\probparams)$ over the parameter distribution $p(\probparams)$,
\begin{equation}\label{eqn:obj_amortized_opt}
\objloss(\model)=\E_{p(\probparams)}[f(\prediction;\probparams)].
\end{equation}
For a fixed $\probparams$ we write $f_\probparams:=f(\cdot\,;\probparams)$ to lighten the notation. We assume the model projects its predictions into $\constr$. For a batch of problem parameters $\train=\{\probparams_i\}_{i=1}^\datasetsize$ and corresponding predictions $\pt_i=\model(\probparams_i)$, replacing the expectation with a sum over $\train$, gradient descent on \cref{eqn:obj_amortized_opt} at learning rate $\learnrate$ is
\begin{equation}\label{eqn:obj_amortized_opt_grad}
\modelparams\gets\modelparams-\learnrate\textstyle\sum_{i}\nabla_\modelparams\pt_i\,\nabla f_{\probparams_i}(\pt_i),
\end{equation}
where $\nabla_\modelparams\pt_i$ is the transposed Jacobian of the $i$-th prediction with respect to the model parameters $\modelparams$.
The same learning framework can be applied to potential VIs since they can be reformulated as constrained optimization problems, yielding $\nabla f_\probparams=\opfun_\probparams$, where $\opfun_\probparams:=\op[\cdot;\probparams]:\constr \to \R^\opdim$ for a fixed $\probparams$.

Therefore, a natural extension is to apply this approach to predicting VI solutions by replacing the objective gradient with the VI operator,
\begin{equation}\label{eqn:obj_loss_update}
\modelparams\gets\modelparams-\learnrate\textstyle\sum_{i}\nabla_\modelparams\pt_i\,\opfun_{\probparams_i}(\pt_i).
\end{equation}
This approach can be seen as a batched version of \cref{eqn:projection_method} where solutions are coupled through the parameters of the model.
The following proposition demonstrates that this training strategy can fail to converge even for a simple linear model.
\begin{proposition}\label{prop:obj_loss_divergence}
    There exists a non-potential monotone $\VI[\opfun_\probparams]$ parametrized by $\probparams\sim p(\probparams)$ and some model linear in its parameters, for which the predictions fail to converge to the corresponding solutions when the model parameters are updated according to \Cref{eqn:obj_loss_update}. This holds for every non-empty fixed batch drawn from $p(\probparams)$, every learning rate $\learnrate > 0$, and every parameter initialization with at least one non-solution prediction.
\end{proposition}
\begin{proof}[Proof sketch]
    Take $\constr=\R^2$ and the operator
    \[\opfun_\probparams(\vz) = \begin{bmatrix}
    0&\omega\\-\omega&0
\end{bmatrix}\pt\] with $\omega\in[1,2]$. The VI solution is zero, but with a model $\model(\omega)=\omega\modelparams$, the batch update increases $\|\modelparams\|$ at every step from a nonzero initialization.
\end{proof}
\begin{remark}We take a linear model so the linearization error of the parameter update is zero, which simplifies the counterexample. We expect the result to extend to non-linear models, due to divergence results for similar settings~\citep[e.g.,][]{baird_residual_1995,tsitsiklis_analysis_1997}.
\end{remark}

Therefore, there is a need for methods able to learn the solution maps of non-potential VIs.

\section{Learning to solve non-potential VIs}\label{sec:method}
Let $\opfun_\probparams(\pt)$ be a monotone $\lipsconst$-Lipschitz VI operator parametrized by $\probparams\in \R^\probparamdim$.
Our goal is to train a model $\model: \R^\probparamdim\to\constr$, with parameters $\modelparams \in \R^\modelparamdim$, that predicts an element in $\SOL[\opfun_\probparams]$ given $\probparams$.
The learned solution map can be integrated into both classical (e.g., mathematical programs with equilibrium constraints) and deep learning-based~\citep[e.g.,][]{thoma_deep_2026} system design methods.

We propose AmortizedEG, a self-supervised training algorithm inspired by the family of extragradient algorithms~\citep{korpelevich_extragradient_1976,iusem_variant_1997,solodov_new_1999}, shown in \Cref{alg:ours}. Given the prediction $\pt_i=\model(\probparams_i)$ for each element of the batch $\train$, we compute a lookahead point $\lookaheadpt_i$ according to some stepsize $\stepsize>0$. Using \Cref{alg:linesearch}, we find a point $\interpolatedpt_i$ between $\pt_i$ and $\lookaheadpt_i$ such that $\interpolatedpt_i$ and $\opfun_{\probparams_i}(\interpolatedpt_i)$ define a hyperplane separating $\pt_i$ from $\SOL[\opfun_{\probparams_i}]$.
We then update the model parameters by
\begin{equation}\label{eqn:our_loss}
\modelparams\gets\modelparams-\learnrate^\step\textstyle\sum_i\mask_i\nabla_\modelparams\pt_i\,\opfun_{\probparams_i}(\interpolatedpt_i),
\end{equation}
where $\mask_i$ is a per-sample mask described below. Compared with \cref{eqn:obj_loss_update}, the operator is evaluated at $\interpolatedpt_i$ rather than $\pt_i$, which pushes each prediction toward a hyperplane separating it from the solution set, while the learning rate plays the role of the relaxation parameter $\learnrate$ in \Cref{alg:hpp_algo}. Rather than sample weights, we introduce the mask $\mask$ that disables samples where the current learning rate $\learnrate^\step$ could move the prediction past the separating hyperplane. Therefore, we require $\learnrate^\step\to0$ so all samples are eventually enabled. \Cref{alg:ours} provably converges to solutions of a fixed batch of monotone Lipschitz VIs.
\begin{algorithm}
\caption{Amortized extragradient (AmortizedEG)}\label{alg:ours}
\begin{algorithmic}[1]
\REQUIRE Model $\model$, learning rate schedule $\{\learnrate^\step\}_{\step=1}^{\trainsteps}$, lookahead step size $\stepsize$, dataset $\train=\{\probparams_i\}_{i=1}^{\datasetsize}$.
\FOR{$\step=1,\ldots,\trainsteps$}
    \FORALL{$i=1,\dots,\datasetsize$ \textbf{in parallel}}
        \STATE $\pt_i\gets\model(\probparams_i)$
        \STATE $\lookaheadpt_i\gets\projconstr\left(\pt_i-\stepsize\opfun_{\probparams_i}(\pt_i)\right)$
        \STATE $\interpolatedpt_i\gets\operatorname{LineSearch}(\pt_i,\lookaheadpt_i,\opfun_{\probparams_i})$\label{line:linesearch}
        \STATE $\mask_i\gets\mathbf{1}\left\{2\langle\opfun_{\probparams_i}(\interpolatedpt_i),\pt_i-\interpolatedpt_i\rangle>\learnrate^\step\ntkupper\|\opfun_{\probparams_i}(\interpolatedpt_i)\|^2\right\}$\label{line:mask}
    \ENDFOR
    \STATE $\modelparams\gets\modelparams-\learnrate^\step\textstyle\sum_i\mask_i\nabla_\modelparams\pt_i\,\opfun_{\probparams_i}(\interpolatedpt_i)$
\ENDFOR
\end{algorithmic}
\end{algorithm}

To analyze the convergence of \cref{alg:ours}, we track the predictions rather than the parameters. Let $\predictionstack$ and $\opstack_\mask^\step$ denote the block vectors with $\pt_i$ and $\mask_i\opfun_{\probparams_i}(\interpolatedpt_i)$ in the $i$-th block, $\mJ_\modelparams=\partial\predictionstack/\partial\modelparams$, and $\ntk=\mJ_\modelparams\mJ_\modelparams^\top$ the neural tangent kernel~\citep[NTK, see][]{jacot_neural_2018,lee_wide_2019}. A first-order expansion of \cref{eqn:our_loss} gives
\begin{equation}\label{eqn:update}
\predictionstack^\nextstep=\predictionstack^\step-\learnrate^\step\ntk^\step\opstack_\mask^\step+\errorstack^\step,
\end{equation}
where $\errorstack^\step$ collects the linearization error.

\begin{theorem}[Convergence of \Cref{alg:ours}, informal]\label{thm:convergence-informal}
Suppose
each operator $\opfun_{\probparams_i}(\pt)$ is monotone and $\lipsconst$-Lipschitz. Suppose further that the predictions eventually lie in an affine space containing a solution and from then on, the range of the neural tangent kernel contains the direction of this space, and its positive eigenvalues lie in $[\ntklower, \ntkupper]$.
If the kernel variation and
the linearization error are summable, and
the learning rates decay to zero with a divergent sum, then the predictions converge to solutions of $\train$.
\end{theorem}

\begin{proof}[Proof sketch]
    We apply variable metric quasi-Fej\'{e}r arguments \citep{combettes2013variable} to kernel gradient descent~\citep{jacot_neural_2018} to show predictions of a model trained according to \Cref{alg:ours} converge to an element of $\solprodset=\Pi_{i=1}^\datasetsize\SOL[\opfun_{\probparams_i}]$.
    We show that each error-free update in \cref{eqn:update} gives descent in the squared distance to solutions in this affine space, measured in the NTK pseudo-inverse metric. The resulting
    quasi-Fej\'{e}r arguments show that even with linearization errors, the sequence converges to a point in $\solprodset$ under the stated assumptions.
    See \Cref{thm:convergence} in the appendix for the complete proof.
\end{proof}

\paragraph{Implementation details}
In practice, we tune the learning rate schedule and the lookahead step size. We find that the effective learning rate in our experiments is much smaller than the sample weights during training,
so there is little risk that a parameter update moves a prediction past the separating hyperplane, and we can avoid computing the mask on line~\ref{line:mask}. Furthermore, this avoids computing $\ntkupper$ during training, which can be challenging for models with many parameters.
We find that after tuning the lookahead step size, the line search on line~\ref{line:linesearch} usually terminates immediately or after a single iteration, and thus the search procedure is not computationally expensive.

Problems may have equilibria that sit on the boundary of $\constr$ (for instance, pure strategies in zero-sum games) and thus \Cref{thm:convergence-informal} requires that our model be able to make predictions \emph{on} the boundary. This restricts us to using projections like sparsemax for the probability simplex or ReLU for the positive orthant, both of which suffer from vanishing gradients at the boundary. In contrast, under smooth projections like softmax and softplus, predictions can never reach the boundary. This puts our theoretical convergence result at odds with our experimental results on zero-sum games, where we find a model using softmax performs better than one using sparsemax (see \Cref{tab:nash_results}). We remark that in our experiments we take a typical self-supervised learning approach by sampling fresh problem instances on each training step, rather than using a fixed batch.

\section{Experiments}
We aim to answer the following questions:
\begin{enumerate}[nosep]
    \item How does our method compare to existing methods for predicting Nash equilibria?
    \item How does self-supervised amortized optimization compare to our method on increasingly non-potential VIs?
    \item Does warm-starting a classical solution algorithm with our predictions save time overall, once inference is accounted for?
\end{enumerate}
We define two experimental settings:
\paragraph{Zero-sum game}
We generate uniform random payoff matrices and normalize them so they have unit variance, mirroring the setup in \citet{liu_nfgtransformer_2024}. The game is defined as in Example~\ref{ex:zero_sum} and we experiment with two game sizes, $m=n\in\{16,64\}$.

\paragraph{Spatial price equilibrium}
In keeping with Example~\ref{ex:spe}, we set the number of producers $m=3$ and the number of consumers $n=4$, and take the supply $\supply=\supplypriceA(\supplypricevec-\supplypriceb)$, the demand $\demand=\demandpriceA(\demandpriceb-\demandpricevec)$, and the transportation costs $\aflowcost(\aflow)=\flowcosta\aflow+\aflowcostb$ to be affine. The shipments then have the closed form $\aflow=\max(0,\ademandpricevec-\asupplypricevec-\aflowcostb)/\flowcosta$, giving the operator
\[
\opfun(\pt)=\begin{bmatrix}
    \supplypriceA(\supplypricevec-\supplypriceb)-\outflow\\
    \inflow-\demandpriceA(\demandpriceb-\demandpricevec)
\end{bmatrix}.
\]
The problem is therefore parametrized by $\probparams=(\supplypriceA,\supplypriceb,\flowcosta,\flowcostb,\demandpriceA,\demandpriceb)$. The intercepts $\supplypriceb$ and $\demandpriceb$ are the prices at which supply and demand vanish, and $\aflowcostb$ is the cost of shipping the first unit along route $(i,j)$. The transportation cost slope $\flowcosta=20$ is shared by all routes and fixed across problem instances, and the remaining parameters are drawn at random. The entries of the intercepts are drawn i.i.d.~from $\asupplypriceb\sim \mathcal U(1, 3)$, $\ademandpriceb\sim \mathcal U(4, 8)$, and $\aflowcostb\sim \mathcal U(0.5, 3)$. The matrix $\supplypriceA=\monoconst \identity + \frac{1}{m}\rmA\rmA^\top +\kappa(\rmB-\rmB^\top)$ is generated from $m\times m$ matrices $\rmA$ and $\rmB$ with i.i.d.~entries $\ermA_{ij},\ermB_{ij}\sim\mathcal N(0, 0.4^2)$, and $\demandpriceA$ in the same way from $n\times n$ matrices. The first term ensures the operator is at least $\monoconst$-strongly monotone and, with the second term, forms the symmetric part of the Jacobians of the supply and demand functions. We set $\monoconst=0$, so the operator is not guaranteed to be uniformly strongly monotone. The last term is skew-symmetric, so $\kappa$ controls the strength of the rotational component of the operator Jacobian relative to its symmetric component. This configuration ensures about 80\% of routes are open (i.e.,~have non-zero flow) at equilibrium with $\kappa=5$, and about 50\% at $\kappa=0$.
We sweep $\kappa\in\{0,1,\dots,5\}$: $\kappa=0$ gives symmetric Jacobians of $\supply$ and $\demand$ and hence a potential problem, and larger values give increasingly non-potential problems.

\paragraph{Metrics}
We measure the distance of a prediction from equilibrium by the natural residual,
\[
\natres(\vz)=\|\natmap(\vz)\|=\|\vz-\projconstr(\vz - \op)\|.
\]
The natural map $\natmap$ is zero for VI solutions, regardless of the properties of $\opfun$~\citep{facchinei_finite-dimensional_2004}.

For zero-sum games we also report the Nikaido--Isoda (NI) gap, also known as \newterm{NashConv} or exploitability, which is common in the Nash equilibrium-prediction literature where it is used as a loss. Mathematically,
\begin{align}\label{eqn:nashconv}
\operatorname{NashConv}(\vz)&=\max_{\ptwo^\prime\in\Delta^n}\pone^\top\payoff\ptwo^\prime-\min_{\pone^\prime\in\Delta^m}\pone^{\prime\top}\payoff\ptwo\nonumber\\
&=\max_{\vz^\prime\in \constr}\langle \op, \vz-\vz^\prime\rangle.
\end{align}
NashConv is infinite in the spatial price equilibrium in Example~\ref{ex:spe} since the prices are unconstrained.

\paragraph{Results}
To predict equilibria in zero-sum games, we compare training the NfgTransformer~\citep{liu_nfgtransformer_2024} with AmortizedEG to the original approach of gradient descent on NashConv. Our zero-sum game setting generates problems with equilibria on the boundary of the feasible space.
We test two output projections: sparsemax, which can make predictions on the boundary as \Cref{thm:convergence-informal} requires, and softmax, which cannot (see the implementation details in \Cref{sec:method} for additional discussion). Gradient descent on NashConv imposes no restriction on the projection, so the baseline uses softmax as it performs better.
As shown in \Cref{tab:nash_results}, our method achieves a lower natural residual than the baseline for both architectures, both game sizes, and either projection. Surprisingly, with a softmax projection, our method also achieves a lower NashConv, the baseline's training objective.
We hypothesize that although softmax cannot produce solutions on the boundary, it does not suffer from vanishing gradients, resulting in better predictions.

\begin{table*}[t]
    \caption{Method performance predicting equilibria in random zero-sum games. We compare our training approach (AmortizedEG) to the baseline of gradient descent on NashConv for the best performing architectures of \citet{liu_nfgtransformer_2024}. With a softmax projection, our method achieves a lower NashConv, the baseline's training objective. Metrics are averaged over ten seeds.}\label{tab:nash_results}
    \centering
    \vspace{0.5em}
        \begin{tabular}{|lll||cc|cc|}
        \hline
         \multirow{2}{*}{Model} &  \multirow{2}{*}{Algorithm} & \multirow{2}{*}{Projection} & \multicolumn{2}{c|}{NashConv} & \multicolumn{2}{c|}{Nat. Residual}\\
         &&&16$\times$16 & 64$\times$64&16$\times$16 & 64$\times$64\\\hline
        \multirow{3}{*}{NfgTransformer(D=64,K=8,A=2)} &
        GD+NashConv& Softmax &0.0257&0.0404&0.104&0.146\\
        & AmortizedEG &Sparsemax&0.0313&0.0446&0.0964&0.141\\
        & AmortizedEG &Softmax&\textbf{0.0182}&\textbf{0.0373}&\textbf{0.0657}&\textbf{0.130}\\\hline
        \multirow{3}{*}{NfgTransformer(D=128,K=8,A=1)} &
        GD+NashConv&Softmax&0.0337&0.0410&0.122&0.146\\
        & AmortizedEG &Sparsemax&0.0374&0.0458&0.111&0.143\\
        & AmortizedEG & Softmax&\textbf{0.0244}&\textbf{0.0405}&\textbf{0.0822}&\textbf{0.135}\\\hline
    \end{tabular}

\end{table*}

\begin{figure}
    \centering
    \includegraphics[width=\linewidth]{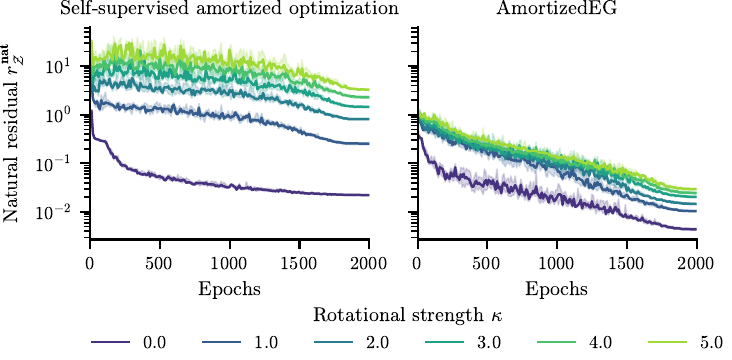}
    \caption{Validation natural residual of self-supervised amortized optimization (left) and AmortizedEG (right) on spatial price equilibrium problems of increasing operator Jacobian rotational strength $\kappa$. Lines are the median over ten seeds and bands the inter-quartile range. Self-supervised amortized optimization degrades as $\kappa$ grows, whereas AmortizedEG is largely insensitive to $\kappa$.}\label{fig:spe_residual_curves}
\end{figure}

Next, we compare AmortizedEG to self-supervised amortized optimization (Equation~\ref{eqn:obj_loss_update}) to train the model described in Appendix~\ref{app:spe_model} on increasingly non-potential spatial price equilibria.
As shown in \Cref{fig:spe_residual_curves}, the final natural residual of self-supervised amortized optimization grows by about two orders of magnitude from $\kappa=0$ to $\kappa=5$, whereas AmortizedEG reaches a lower residual at every $\kappa$ and is far less sensitive.
For $\kappa>0$, the training loss of self-supervised amortized optimization plateaus for most of training (\Cref{fig:spe_train_loss_curves} in Appendix~\ref{app:spe_training_curves}), suggesting that training itself stalls.

\begin{figure}
    \centering
    \includegraphics[width=\linewidth]{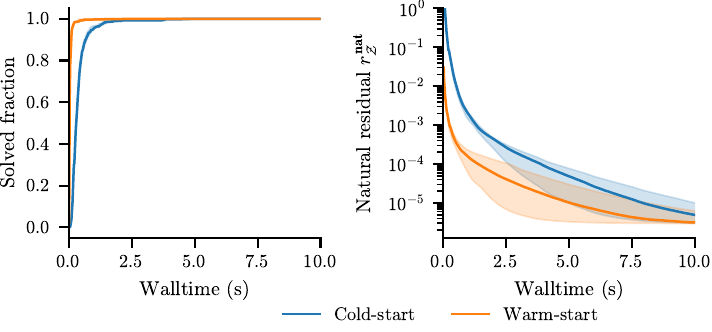}
    \caption{Fraction of problems with natural residual below $10^{-2}$ (left) and natural residual (right) against walltime for a classical solver, cold-started or warm-started from AmortizedEG predictions, on spatial price equilibrium problems with $\kappa=5$. Lines are the median over ten seeds and bands the inter-quartile range. Including about 0.01s of inference, warm-starting reaches the threshold about 0.5s sooner.}
    \label{fig:warm-start}
\end{figure}

Finally, we use predictions from a model trained by AmortizedEG to warm-start a classical solution algorithm (\Cref{alg:hpp_algo}) when solving spatial price equilibrium problems with $\kappa=5$.
The warm-started algorithm reaches a natural residual of $10^{-2}$ about 0.5s sooner than a cold-started one, including inference time of approximately 0.01s (\Cref{fig:warm-start}).
In system design problems where the equilibrium is repeatedly computed under different candidate designs, these savings accumulate and can quickly outweigh the cost of training the model.

\section{Related work}
Non-potential variational inequalities (VIs) model equilibria in multi-agent systems where agents pursue heterogeneous objectives, such as energy markets, online auctions, and transportation networks~\citep{nagurney_spatial_1999,facchinei_finite-dimensional_2004}.
These problems are challenging to solve because the VI operator is not the gradient of any scalar potential, so their stationary points (equilibria) cannot be found by minimizing an objective given by the problem itself.
Two broad approaches address this challenge: solution algorithms that work with the operator directly~\citep[e.g.,][Vol. 2]{facchinei_finite-dimensional_2004}, and reformulations as optimization problems using merit functions, whose minimizers coincide with equilibria of the original problem~\citep[e.g.,][]{fukushima_equivalent_1992}.
Both approaches appear in work treating deep learning and VIs.

\paragraph{Amortized optimization.}
Fully amortized optimization learns a mapping from problem parameters to solutions~\citep{chen_learning_2022,amos_tutorial_2023,hentenryck_optimization_2025}. Many works train models in a self-supervised manner, using extensions of \Cref{eqn:obj_amortized_opt} that accommodate complex constraints like Lagrangians~\citep{donti_dc3_2021,park_self-supervised_2022} or using KKT residuals, which act as a merit function~\citep{sun_learning_2019,hoffmann_optimality-informed_2025,luken_self-supervised_2026}, optionally after pretraining on cheap labels~\citep{nguyen_cheap_2026}. We remark that for convex problems, the primal-dual Lagrangian \emph{is} a saddle-point problem, a canonical monotone non-potential VI, so our method could be applied to amortized optimization in this way.
Recent focus has been on feasibility, which is enforced by completion, repair, or projection layers~\citep{donti_dc3_2021,nguyen_fsnet_2025,grontas_pinet_2026,chzhen_improving_2026}; these are complementary to our method, which only assumes that predictions are mapped onto $\constr$ by a differentiable projection or a differentiable approximation of one.
Finally, we include amortized convex games in this section due to their optimization formulation. For example, WardropNet~\citep{jungel_wardropnet_2024} learns to predict symmetric traffic equilibria, which minimize the convex Beckmann potential, using a Fenchel-Young loss. \citet{ma_large-scale_2025} predict market equilibria from context, building on the convex formulation introduced by \citet{gao_first-order_2020}.
\paragraph{Non-potential VIs and deep learning.}
Training problems with non-potential structure appear in reinforcement learning~\citep{baird_residual_1995,tsitsiklis_analysis_1997,bertsekas_projected_2009} and adversarial learning~\citep{pinto_robust_2017,mescheder_numerics_2018,mescheder_which_2018,azizian_tight_2020,gidel_variational_2020,gidel_limited-capacity_2021}. In particular, semi-gradient temporal-difference learning has the same form as the update in \Cref{eqn:obj_loss_update}: it diverges off-policy~\citep{baird_residual_1995}, but converges on-policy, where its operator is strongly monotone, including with wide neural networks~\citep{tsitsiklis_analysis_1997,cai_neural_2019}. Later works study these problems more generally~\citep{flokas_solving_2021,mladenovic_generalized_2021,sakos_exploiting_2023,dx27_solving_2025}. Notably, \Cref{eqn:our_loss} resembles an extragradient update of the model parameters, as proposed by \citet{gidel_variational_2020}, except that the lookahead step is in the output space of the model. This reflects that we are learning to solve VIs, rather than solving a training problem with hidden VI structure. Empirically, we found that a lookahead step in the parameter space was too small to be effective in our setting.

Conversely, deep learning methods have been applied to solving VIs. Mostly, these focus on infinite-dimensional elliptic and parabolic VIs, framed as adversarial learning~\citep{alphonse_neural_2024} or trained with merit functions~\citep{raghunathan_game_2019,zhao_neural_2025} or physics-informed residuals~\citep{wu_solving_2024,gao_prox-pinns_2025}. Similarly, these methods treat solving the VI as the training problem itself. We learn a mapping from VI parameters to solutions, applying extragradient in the output space to amortize the solve across instances, which we can view as meta-learning for these problems.

\paragraph{Learning to predict Nash equilibria.}
A line of work learns to predict Nash equilibria of normal- and extensive-form games~\citep{ling_what_2018,feng_neural_2021,marris_turbocharging_2023,liu_nfgtransformer_2024}, motivated by multi-agent learning, with theoretical work establishing the PAC learnability of equilibrium prediction~\citep{duan_is_2023} and exploring equivariant architectures~\citep{duan_are_2023,liu_nfgtransformer_2024}. These methods typically use the Nikaido--Isoda gap (Equation~\ref{eqn:nashconv}), called NashConv or exploitability in this literature, as a loss. Computing the gap requires the best response, which can be computationally complex, and also requires knowledge of the game structure itself. Furthermore, the gap is infinite whenever $\constr$ is unbounded, as in the spatial price equilibrium. \citet{condorelli_deep_2025} take an adversarial learning approach, which amounts to simultaneous gradient descent in output space and carries no convergence guarantee. Our approach requires only $\opfun$ and $\projconstr$, is defined for unbounded $\constr$, and improves upon NashConv training of the same architecture (\Cref{tab:nash_results}).

\paragraph{Equilibrium solvers as implicit layers.}
VI solutions are fixed points, and a line of work integrates them into deep learning pipelines as implicit layers~\citep{ling_what_2018,li_end--end_2020,mckenzie_operator_2024,liu_end--end_2023,liu_end--end_2025}.
These methods require solving the fixed-point problem at inference, which is exactly the cost we are trying to amortize. Exceptions are \citet{venkataraman_neural_2021} and \citet{sambharya_learning_2023}, which learn warm-starts for fixed-point algorithms, but these have not yet been applied to VIs.
\citet{schwab_deep_2022} show that unrolled projected iterations for matrix VIs are ReLU networks; their weights are constructed rather than learned, so the result concerns expressivity rather than amortization.

\paragraph{Incentive and mechanism design.}
Incentive design involves choosing rewards and penalties to steer behaviour toward a desired outcome, while mechanism design is typically the broader discipline of designing the rules of a game. Such system design problems are bilevel: the lower level is an equilibrium computation repeated for every candidate design. Existing methods differentiate through the equilibrium~\citep{ling_large_2019,li_end--end_2020,thoma_deep_2026} or interleave design and play in a single loop~\citep{liu_inducing_2022}. Our surrogate provides a fast, differentiable lower level for such pipelines, which is the motivation for our work.

\section{Conclusion}
Designing multi-agent systems requires repeatedly solving VIs with different system parameters.
Existing learned surrogates for these problems lack convergence guarantees in the non-potential case, where the solution is not the minimizer of any potential.
We showed that self-supervised amortized optimization can fail to converge on non-potential problems. To address this gap, we proposed AmortizedEG and proved that the resulting predictions converge to solutions of any fixed set of monotone Lipschitz VIs under assumptions on the neural tangent kernel and linearization error. In a spatial price equilibrium environment, the predictive performance of self-supervised amortized optimization degrades as the rotational component of the operator Jacobian strengthens, while our method remains accurate. In random zero-sum games, a model trained using our method outperforms the same model trained with gradient descent on NashConv in terms of the natural residual and, with a softmax projection, also in terms of NashConv. Finally, warm-starting a classical solution algorithm with our predictions reduces solve time.

AmortizedEG provably converges for a fixed set of monotone Lipschitz VIs, yet many interesting problems, such as general-sum games, are non-monotone. Our convergence proof does not use monotonicity directly, only the Minty condition, which also holds for some non-monotone operators, such as pseudomonotone ones~\citep{solodov_new_1999}. Beyond such problems, the theoretical and experimental behaviour of our method remains unexplored, and this represents an important next step in this line of work. Additionally, applying our method to reinforcement learning and, more generally, to problems with hidden non-potential structure is a promising direction.

We introduced a method for training a fast, differentiable solution map for non-potential VIs, which can serve as the lower level of bilevel system design pipelines. Applying it to the design of energy markets and transportation networks motivated our approach and is a natural next step.


\section*{Reproducibility statement}

Our code is available at \href{https://github.com/ben-hudson/learning-to-solve-vis}{here}. Non-default hyperparameters for our experiments are listed in \Cref{tab:zero_sum_hyperparams} (Appendix~\ref{app:zero_sum_hyperparams}) and \Cref{tab:spe_hyperparams} (Appendix~\ref{app:spe_hyperparams}). All experiments were carried out on the Mila cluster. The warm- and cold-starting experiments were carried out sequentially on a single node to reduce bias introduced by hardware differences.

\section*{Acknowledgments}
This work was supported by an NSERC Canada Graduate Scholarship, a Canada CFAIR AI Chair, the Canada Research Chair 950-232244, and the IVADO R9 Cluster (Supply Chains and Mobility Systems). R.Y. acknowledges support from the Ministry of Innovation, Science and Technology, Israel (Grant No. 1002055048).

\bibliography{references}
\bibliographystyle{icml2026}

\newpage
\appendix
\onecolumn
\section{Appendix}

\subsection{Proof of Proposition~\ref{prop:obj_loss_divergence}}

Take $\omega$ uniform on $[1,2]$, $\constr=\R^2$, and define
\[
\opfun_\probparams(\vz)=\omega\mR\vz,\qquad
\mR=\begin{bmatrix}0&1\\-1&0\end{bmatrix}.
\]
The skew-symmetric Jacobian makes $\opfun_\probparams$ monotone but non-potential.
On $\constr$, solving the VI amounts to finding a zero of $\opfun_\probparams$. Since $\omega > 0$, the solution is zero and is unique.

Take a linear prediction model $\model(\omega)=\omega\modelparams$, with $\modelparams\in\R^2$.
In \Cref{eqn:obj_loss_update}, the parameter Jacobian for sample $i$ is $\omega_i\identity$,
so its operator contribution is $(\omega_i\identity)^\top\opfun_{\probparams_i}(\omega_i\modelparams^\step)
=\omega_i^3\mR\modelparams^\step$. Averaging over $\train=\{\probparams_i\}_{i=1}^\datasetsize$ gives
\[
\modelparams^\nextstep=(\identity-\learnrate c_\train\mR)\modelparams^\step,
\qquad c_\train=\frac{1}{\datasetsize}\sum_{i=1}^\datasetsize\omega_i^3>0.
\]
Since $\mR^\top=-\mR$ and $\mR^\top\mR=\identity$,
\[
\|\modelparams^\nextstep\|^2=(1+\learnrate^2c_\train^2)\|\modelparams^\step\|^2.
\]
For $\learnrate>0$ and $\modelparams^1\ne0$, every prediction norm $\|\model^\step(\omega_i)\|
=\omega_i\|\modelparams^\step\|$ grows geometrically. $\hfill \square$

\subsection{\Cref{alg:ours} convergence proof}
We start by introducing the components of the hyperplane projection algorithm~\citep{iusem_variant_1997} and some initial results, before considering the convergence of \Cref{alg:ours}.
We define the residual for a step size $\stepsize$ as $\residual_\stepsize(\pt)=\pt-\projconstr(\pt-\stepsize\opfun(\pt))$. For any step size $\stepsize > 0$,
\[
\residual_\stepsize(\pt)=0 \iff \pt \in \SOL.
\]
The hyperplane projection algorithm revolves around driving that residual to zero. For a given step $\step$, we denote the current point $\pt^\step$ and the lookahead point $\lookaheadpt^\step=\projconstr(\pt^\step-\stepsize\opfun(\pt^\step))$. We can express the residual as $\residual_\stepsize^\step=\pt^\step-\lookaheadpt^\step$.

The line search procedure (\Cref{alg:linesearch}) exists to avoid assumptions on the Lipschitz constant $\lipsconst$. It finds some interpolated point $\interpolatedpt^\step$ between $\pt^\step$ and $\lookaheadpt^\step$, such that
\begin{equation}\label{eqn:line_search_accept}
\langle \opfun(\interpolatedpt^\step),\pt^\step-\lookaheadpt^\step\rangle\ge \frac{\acceptparam}{\stepsize}\|\pt^\step-\lookaheadpt^\step\|^2,\qquad \interpolatedpt^\step=\pt^\step-\backtrack^\step(\pt^\step-\lookaheadpt^\step),
\end{equation}
where $\acceptparam\in (0, 1)$ and $\backtrack^\step$ is the backtracking distance when the line search terminates.
\begin{lemma}[Line search step lower bound]\label{lem:step-lower-bound}
Let $\pt^\step\in\constr$, and let $\opfun$ be $\lipsconst$-Lipschitz on $\constr$ with $\lipsconst > 0$.
Then the line search terminates after finitely many backtracking steps, and the accepted step satisfies
\[
\backtrack^\step\ge \backtrack_{\min}= \min\left\{1,\frac{1-\acceptparam}{\backtrackparam\stepsize\lipsconst}\right\}.
\]
\end{lemma}
\begin{proof}
We drop the index $\step$.
If $\pt=\lookaheadpt$, the acceptance condition holds trivially at $\backtrack=1$. Otherwise, the variational
characterization of the projection $\lookaheadpt=\projconstr(\pt-\stepsize\opfun(\pt))$, tested at
$\pt\in\constr$, gives
\[
\langle\pt-\stepsize\opfun(\pt)-\lookaheadpt,\pt-\lookaheadpt\rangle\le0
\quad\Longrightarrow\quad
\langle\opfun(\pt),\pt-\lookaheadpt\rangle\ge\frac{1}{\stepsize}\|\pt-\lookaheadpt\|^2.
\]
For $s\in(0,1]$, the point $\pt-s(\pt-\lookaheadpt)$ lies in $\constr$ by convexity, since
$\pt,\lookaheadpt\in\constr$. By Cauchy-Schwarz and Lipschitz continuity,
\[
\big\langle\opfun\big(\pt-s(\pt-\lookaheadpt)\big),\pt-\lookaheadpt\big\rangle
\ge\langle\opfun(\pt),\pt-\lookaheadpt\rangle-s\lipsconst\|\pt-\lookaheadpt\|^2
\ge\left(\frac{1}{\stepsize}-s\lipsconst\right)\|\pt-\lookaheadpt\|^2.
\]
The right-hand side is at least $\frac{\acceptparam}{\stepsize}\|\pt-\lookaheadpt\|^2$ whenever
$s\le(1-\acceptparam)/(\stepsize\lipsconst)$, so every trial step $\backtrackparam^{-i}\le(1-\acceptparam)/(\stepsize\lipsconst)$
is accepted. Since $\backtrackparam^{-i}\to0$, the line search terminates. If $\backtrack=1$, the bound holds. Otherwise
$\backtrack=\backtrackparam^{-i}$ for some $i\ge1$, and the previous trial step $\backtrackparam^{-(i-1)}=\backtrackparam^{-i+1}$ was rejected, so
$\backtrackparam^{-i+1}>(1-\acceptparam)/(\stepsize\lipsconst)$ and $\backtrack=\backtrackparam^{-1}\cdot\backtrackparam^{-i+1}>(1-\acceptparam)/(\backtrackparam\stepsize\lipsconst)$.
\end{proof}

By the Minty condition, the point $\interpolatedpt^\step$ and normal $\opfun(\interpolatedpt^\step)$ define a hyperplane
separating $\pt^\step$ from $\SOL$~\citep{iusem_variant_1997}: any solution $\pt^*\in\SOL$ lies in the non-positive half-space and the current point $\pt^\step$ lies in the positive half-space. Mathematically, \Cref{eqn:separating_hyperplane} holds for $\pt^\step \notin \SOL$.
For $\pt^\step \neq \lookaheadpt^\step$, define a positive weight
\begin{equation}\label{eqn:weight}
\weight^\step=\frac{\langle\opfun(\interpolatedpt^\step),\pt^\step-\interpolatedpt^\step\rangle}{\|\opfun(\interpolatedpt^\step)\|^2}
\end{equation}
such that $\pt^\step-\weight^\step\opfun(\interpolatedpt^\step)$ lies on the separating hyperplane.

\begin{lemma}[Weight lower bound]\label{lem:weight-lower-bound}
Under the assumptions of \Cref{lem:step-lower-bound}, suppose further that
$\|\opfun(\interpolatedpt^\step)\|\le\opbound$ for all $\step$, with $\opbound>0$. Then, with the convention
$\weight^\step=0$ when $\pt^\step=\lookaheadpt^\step$,
\[
\weight^\step\ge\weightlower\|\pt^\step-\lookaheadpt^\step\|^2,
\qquad
\weightlower=\frac{\acceptparam \backtrack_{\min}}{\stepsize \opbound^2}.
\]
\end{lemma}
\begin{proof}
We again drop the indices. If $\pt=\lookaheadpt$, both sides are zero. Otherwise, the acceptance
condition \Cref{eqn:line_search_accept} gives
$\langle\opfun(\interpolatedpt),\pt-\lookaheadpt\rangle\ge\frac{\acceptparam}{\stepsize}\|\pt-\lookaheadpt\|^2>0$,
so $\opfun(\interpolatedpt)\neq0$ and $\weight$ is well defined. Since $\pt-\interpolatedpt=\backtrack(\pt-\lookaheadpt)$,
\[
\weight\|\opfun(\interpolatedpt)\|^2
=\langle\opfun(\interpolatedpt),\pt-\interpolatedpt\rangle
=t\langle\opfun(\interpolatedpt),\pt-\lookaheadpt\rangle
\ge \backtrack\frac{\acceptparam}{\stepsize}\|\pt-\lookaheadpt\|^2.
\]
Dividing by $\|\opfun(\interpolatedpt)\|^2\le\opbound^2$ and applying \Cref{lem:step-lower-bound} gives
$\weight\ge\frac{\acceptparam\backtrack}{\stepsize \opbound^2}\|\pt-\lookaheadpt\|^2\ge\weightlower\|\pt-\lookaheadpt\|^2$.
\end{proof}

We now discuss the convergence of the model predictions under \Cref{alg:ours} to the solutions of a fixed problem set parametrized by $\train=\{\probparams_i\}_{i=1}^\datasetsize$.

Following the convention in the previous section,
let $\interpolatedstack^\step\in \R^{\datasetsize\opdim}$ be the block vector of interpolated points and $\pt^\step$ be the block vector of predictions. Let $\weightstack^\step \in\R^{\datasetsize}$ be the corresponding vector of weights. Let $\ntk^\step = \mJ^\step(\mJ^\step)^\top$ be the empirical neural tangent kernel, where $\mJ^\step$ is the parameter Jacobian of $\predictionstack^\step$ and upper-bounded $\ntk^\step\preceq\ntkupper\identity$ as required.
\begin{equation}
\maskset^\step=\{i:\ \weight_i^\step > \frac{\learnrate^\step\ntkupper}{2}\},\qquad\opstack_{\maskset}^\step(\predictionstack)=\begin{cases}
    \opfun(\pt_i;\probparams_i)&i\in\maskset^\step\\0&\mathrm{otherwise}
\end{cases}
\end{equation}
where $\learnrate^\step$ is the current learning rate. Then $i\in\maskset^\step$ exactly when $\mask_i=1$ in \cref{alg:ours}, and $\opstack^\step_\maskset(\interpolatedstack^\step)=\opstack_\mask^\step$ in \cref{eqn:update}.
Write $\invntk^\step=(\ntk^\step)^\dagger$, the Moore–Penrose pseudo-inverse of $\ntk^\step$ (which reduces to ordinary inverse whenever $\ntk^\step$ is non-singular), and $\|\vx\|_\mM^2=\vx^\top\mM\vx$.
Let $P^\step = \invntk^\step\ntk^\step$ be the orthogonal projector onto $\operatorname{range}(\ntk^\step)$. Since $\ntk^\step\invntk^\step\ntk^\step=\ntk^\step$ by the property of pseudo-inverse, the error-free parameter prediction for \Cref{alg:ours} is
\[
\begin{aligned}
\tilde \predictionstack^\nextstep-\predictionstack^*&=\predictionstack^\step-\learnrate^\step\ntk^\step\opstack^\step_\maskset(\interpolatedstack^\step)-\predictionstack^*\\
\|\tilde \predictionstack^\nextstep-\predictionstack^*\|^2_{\invntk^\step}
&=\|\predictionstack^\step-\predictionstack^*\|^2_{\invntk^\step}
-2\learnrate^\step(\predictionstack^\step-\predictionstack^*)^\top
\invntk^\step\ntk^\step\opstack^\step_\maskset(\interpolatedstack^\step)+(\learnrate^\step)^2\bigl(\opstack^\step_\maskset(\interpolatedstack^\step)\bigr)^\top
\ntk^\step\invntk^\step\ntk^\step\opstack^\step_\maskset(\interpolatedstack^\step)\\
&=\|\predictionstack^\step-\predictionstack^*\|^2_{\invntk^\step} -2\learnrate^\step\langle P^\step(\predictionstack^\step - \predictionstack^*),\opstack^\step_\maskset(\interpolatedstack^\step)\rangle+ (\learnrate^\step)^2\|\opstack^\step_\maskset(\interpolatedstack^\step)\|^2_{\ntk^\step}.
\end{aligned}
\]

To bound the squared distance to $\predictionstack^*$ after the error-free update, suppose $\predictionstack^\step-\predictionstack^*\in\operatorname{range}(\ntk^\step)$ (a condition we verify in the convergence proof below), we have $P^\step(\predictionstack^\step-\predictionstack^*)=\predictionstack^\step-\predictionstack^*$, so
\[
\begin{aligned}
\|\tilde \predictionstack^\nextstep-\predictionstack^*\|^2_{\invntk^\step}&=\|\predictionstack^\step-\predictionstack^*\|^2_{\invntk^\step} -2\learnrate^\step\langle \predictionstack^\step - \predictionstack^*,\opstack^\step_\maskset(\interpolatedstack^\step)\rangle+ (\learnrate^\step)^2\|\opstack^\step_\maskset(\interpolatedstack^\step)\|^2_{\ntk^\step}.
\end{aligned}
\]

By \Cref{eqn:separating_hyperplane,eqn:weight}, we have
$\langle\opfun(\interpolatedpt_i^\step;\probparams_i),\pt_i^\step-\pt_i^*\rangle
\ge\langle\opfun(\interpolatedpt_i^\step;\probparams_i),\pt_i^\step-\interpolatedpt_i^\step\rangle
=\weight_i^\step\|\opfun(\interpolatedpt_i^\step;\probparams_i)\|^2$. Together with $\ntk^\step\preceq\ntkupper\identity$, it yields
\[
\begin{aligned}
\|\tilde \predictionstack^\nextstep-\predictionstack^*\|_{\invntk^\step}^2
&\le\|\predictionstack^\step-\predictionstack^*\|^2_{\invntk^\step} -\learnrate^\step\left(2\langle\predictionstack^\step - \predictionstack^*,\opstack^\step_\maskset(\interpolatedstack^\step)\rangle- \learnrate^\step\ntkupper\|\opstack^\step_\maskset(\interpolatedstack^\step)\|^2\right)\\
&=\|\predictionstack^\step-\predictionstack^*\|^2_{\invntk^\step} -\learnrate^\step\sum_{i\in \maskset^\step} \left(2\langle\pt_i^\step - \pt_i^*,\opfun(\interpolatedpt_i^\step;\probparams_i)\rangle - \learnrate^\step\ntkupper\|\opfun(\interpolatedpt_i^\step;\probparams_i)\|^2\right)\\
&\le\|\predictionstack^\step-\predictionstack^*\|^2_{\invntk^\step} -\learnrate^\step \sum_{i\in \maskset^\step}\left(2 - \frac{\learnrate^\step\ntkupper}{\weight_i^\step}\right)\langle\pt_i^\step - \interpolatedpt_i,\opfun(\interpolatedpt_i^\step;\probparams_i)\rangle.\\
\end{aligned}
\]
Applying \Cref{eqn:line_search_accept},
\begin{align}
\|\tilde \predictionstack^\nextstep-\predictionstack^*\|_{\invntk^\step}^2
&\le\|\predictionstack^\step-\predictionstack^*\|^2_{\invntk^\step} -\learnrate^\step\sum_{i\in \maskset^\step} \backtrack_i^\step\left(2 - \frac{\learnrate^\step\ntkupper}{\weight_i^\step}\right)\langle\pt_i^\step - \lookaheadpt_i^\step,\opfun(\interpolatedpt_i^\step;\probparams_i)\rangle.\nonumber\\
&\le\|\predictionstack^\step-\predictionstack^*\|^2_{\invntk^\step} -\learnrate^\step\frac{\acceptparam}{\stepsize}\sum_{i\in \maskset^\step} \backtrack_i^\step\left(2 - \frac{\learnrate^\step\ntkupper}{\weight_i^\step}\right)\|\pt_i^\step - \lookaheadpt_i^\step\|^2.\label{eqn:metric-descent}
\end{align}
Define the descent term in \Cref{eqn:metric-descent} as
\begin{equation}\label{eqn:descent-term}
D^\step=\learnrate^\step\frac{\acceptparam}{\stepsize}\sum_{i\in\maskset^\step}\backtrack_i^\step
\left(2-\frac{\learnrate^\step\ntkupper}{\weight_i^\step}\right)\|\pt_i^\step-\lookaheadpt_i^\step\|^2.
\end{equation}
Every term in the sum is nonnegative, since
$\weight_i^\step>\learnrate^\step\ntkupper/2$ for $i\in\maskset^\step$.

\begin{lemma}[Vanishing residuals]\label{lem:residual-liminf}
Suppose the assumptions of \Cref{lem:weight-lower-bound} hold for all $i$ and $\step$, and that the
learning rates satisfy $\learnrate^\step>0$, $\learnrate^\step\to0$, and $\sum_\step\learnrate^\step=\infty$.
If $\sum_\step D^\step<\infty$, then
\[
\liminf_{\step\to\infty}\ \max_{i}\ \|\pt_i^\step-\lookaheadpt_i^\step\|=0.
\]
\end{lemma}
\begin{proof}
Suppose not. Then there exist $\delta>0$ and $\step_0$ such that
$\max_i\|\pt_i^\step-\lookaheadpt_i^\step\|\ge\delta$ for all $\step\ge\step_0$. Since
$\learnrate^\step\to0$, there is $\step_1\ge\step_0$ such that $\learnrate^\step\ntkupper\le\weightlower\delta^2$
for all $\step\ge\step_1$.

Fix $\step\ge\step_1$ and choose $i$ with $\|\pt_{i}^\step-\lookaheadpt_i^\step\|\ge\delta$.
By Lemma~\ref{lem:weight-lower-bound},
\[
\weight_i^\step\ge\weightlower\delta^2\ge\learnrate^\step\ntkupper>\frac{\learnrate^\step\ntkupper}{2},
\]
so $i\in\maskset^\step$ and $2-\learnrate^\step\ntkupper/\weight_i^\step\ge1$. Since every
term in \Cref{eqn:descent-term} is nonnegative, keeping only the term for $i$ and applying
\Cref{lem:step-lower-bound} gives
\[
D^\step\ge\learnrate^\step\frac{\acceptparam}{\stepsize}\backtrack_i^\step
\|\pt_i^\step-\lookaheadpt_i^\step\|^2
\ge\frac{\acceptparam \backtrack_{\min}\delta^2}{\stepsize}\learnrate^\step.
\]
Summing over $\step\ge\step_1$ and using $\sum_\step\learnrate^\step=\infty$ gives
$\sum_\step D^\step=\infty$, a contradiction.
\end{proof}

\begin{theorem}[Convergence of \Cref{alg:ours}]\label{thm:convergence}
Let $\constr\subset\R^\opdim$ be nonempty, closed, and convex, and let
$\solprodset=\Pi_{i=1}^\datasetsize\SOL[\opfun(\cdot;\probparams_i)]$.
Suppose the following hold.
\begin{enumerate}
\item\label{ass:lipschitz} For each $i$, $\opfun(\cdot;\probparams_i)$ is $\lipsconst$-Lipschitz on $\constr$.
\item\label{ass:minty} For each $i$, $\SOL[\opfun(\cdot;\probparams_i)]\neq\emptyset$, and
  $\langle\opfun(\pt;\probparams_i),\pt-\pt_i^*\rangle\ge0$ for all $\pt\in\constr$ and
  $\pt_i^*\in\SOL[\opfun(\cdot;\probparams_i)]$.
  \item\label{ass:affine-space} For some $\step_0$ and a linear subspace $\subspace$, the affine space $\pt^{\step_0} + \subspace$ contains all predictions $\pt^{\step}$ for $\step \geq \step_0$, and at least one solution in $\solprodset$.
\item\label{ass:kernel} For $\step \geq \step_0$, the kernel satisfies $\subspace\subseteq\operatorname{range}(\ntk^\step)$ and has positive eigenvalues in $[\ntklower,\ntkupper]$. Assume
  $\sum_\step\|\ntk^\nextstep-\ntk^\step\|<\infty$ and use $\ntkupper$ in the activation mask.
\item\label{ass:linearization} The linearization error
  $\errorstack^\step=\predictionstack^\nextstep-\tilde\predictionstack^\nextstep$ satisfies
  $\sum_\step\|\errorstack^\step\|<\infty$.
\item\label{ass:learnrate} The learning rates satisfy $\learnrate^\step>0$, $\learnrate^\step\to0$, and
  $\sum_\step\learnrate^\step=\infty$.
\end{enumerate}
Then $\predictionstack^\step\to\predictionstack^\infty$ for some $\predictionstack^\infty\in\solprodset$.
In particular, $\residual_i^\step\to0$ for all $i$.
\end{theorem}

\begin{proof}
By assumption~\ref{ass:affine-space}, $\solprodset_\subspace:=\solprodset\cap(\predictionstack^{\step_0}+\subspace)$ is nonempty.
Fix $\predictionstack^*\in\solprodset_\subspace$. For $\step \geq \step_0$, assumptions~\ref{ass:affine-space} and~\ref{ass:kernel} give $\pt^\step - \pt^* \in \subspace \subseteq \operatorname{range}(\ntk^\step)$.
Since the model maps into $\constr$, $\pt_i^\step\in\constr$, so by convexity
$\interpolatedpt_i^\step\in\constr$, so assumption~\ref{ass:minty} gives
\Cref{eqn:separating_hyperplane} for each sample, and hence \Cref{eqn:metric-descent}.

\emph{Quasi-Fej\'er inequality.}
The difference $\pt^{\nextstep} - \pt^\step$ lies in $\subspace$, which is contained in the ranges of both $\ntk^\step$ and $\ntk^{\nextstep}$ by assumption~\ref{ass:kernel}.
Projection onto either range then gives $P^{\step+1}(\pt^{\step+1} - \pt^\step) = P^{\step}(\pt^{\step+1} - \pt^\step) = \pt^{\step+1} - \pt^\step$.
Using $P^\step = \ntk^\step \invntk^\step$ and $P^{\step+1} = \ntk^{\step+1} \invntk^{\step+1}$, we have
\begin{equation}\label{eq:w_norm_reduction}
    \begin{aligned}
\|\predictionstack^\nextstep-\predictionstack^*\|_{\invntk^\nextstep}^2 -\|\predictionstack^\nextstep-\predictionstack^*\|_{\invntk^\step}^2
&=(\predictionstack^\nextstep-\predictionstack^*)^\top (\invntk^\nextstep P^\step-P^\nextstep\invntk^\step)(\predictionstack^\nextstep-\predictionstack^*)\\
&=(\predictionstack^\nextstep-\predictionstack^*)^\top \invntk^\nextstep(\ntk^\step-\ntk^\nextstep)\invntk^\step(\predictionstack^\nextstep-\predictionstack^*)\\
&\le\|\invntk^\nextstep(\predictionstack^\nextstep-\predictionstack^*)\|\, \|\ntk^\nextstep-\ntk^\step\|\,\|\invntk^\step(\predictionstack^\nextstep-\predictionstack^*)\|\\
&\le\ntklower^{-2}\|\ntk^\nextstep-\ntk^\step\|\,\|\predictionstack^\nextstep-\predictionstack^*\|^2,
\end{aligned}
\end{equation}
where the first inequality uses Cauchy-Schwarz and the second uses the lower-bound of the eigenvalues $\ntklower$ (assumption~\ref{ass:kernel}).
Since $\pt^{\step + 1} - \pt^*$ is in the range of $\ntk^\step$, we have its squared Euclidean norm bounded by $\ntkupper\|\predictionstack^\nextstep-\predictionstack^*\|_{\invntk^\step}^2$.
Hence, arranging \Cref{eq:w_norm_reduction}, we have $\|\predictionstack^\nextstep-\predictionstack^*\|_{\invntk^\nextstep}^2 \le(1+\delta^\step)\|\predictionstack^\nextstep-\predictionstack^*\|_{\invntk^\step}^2$
with $\delta^\step=\ntkupper\ntklower^{-2}\|\ntk^\nextstep-\ntk^\step\|$ summable.

Combining this and
assumption~\ref{ass:linearization} with \Cref{eqn:metric-descent,eqn:descent-term} gives
\begin{equation}\label{eqn:qf}
\|\predictionstack^\nextstep-\predictionstack^*\|_{\invntk^\nextstep}^2
\le(1+\alpha^\step)\|\predictionstack^\step-\predictionstack^*\|_{\invntk^\step}^2-D^\step+\varepsilon^\step,
\end{equation}
where $(\alpha^\step)$ and $(\varepsilon^\step)$ are summable and independent of $\predictionstack^*$.
Since $D^\step\ge0$, applying the Robbins--Siegmund lemma~\citep{robbins_convergence_1971} to
\Cref{eqn:qf} with $\predictionstack^*\in\solprodset_\subspace$ fixed shows that
$\|\predictionstack^\step-\predictionstack^*\|_{\invntk^\step}$ converges and that
$\sum_\step D^\step<\infty$. As this holds for every $\predictionstack^*\in\solprodset_\subspace$, and
$\|\cdot\|^2\le\ntkupper\|\cdot\|^2_{\invntk^\step}$, the sequence $(\predictionstack^\step)$ is bounded.
In the terminology of~\citet{combettes2013variable}, $(\predictionstack^\step)$ is variable-metric
quasi-Fej\'er monotone with respect to $\solprodset_\subspace$.

\emph{A cluster point in $\solprodset$.}
Since $(\predictionstack^\step)$ is bounded (the finitely many iterates before $\step_0$ are trivially bounded), there exists $\iteratebound>0$ with
$\|\pt_i^\step-\pt_i^*\|\le\iteratebound$ for all $i$ and $\step$. As
$\pt_i^*=\projconstr\left(\pt_i^*-\stepsize\opfun(\pt_i^*;\probparams_i)\right)$, $\projconstr$ is nonexpansive, and $\opfun(\cdot;\probparams_i)$ is $\lipsconst$-Lipschitz,
$\|\lookaheadpt_i^\step-\pt_i^*\|\le(1+\stepsize\lipsconst)\iteratebound$. The point $\interpolatedpt_i^\step$ lies
on the segment between $\pt_i^\step$ and $\lookaheadpt_i^\step$, so by convexity of the norm and Lipschitz continuity,
\[
\|\opfun(\interpolatedpt_i^\step;\probparams_i)\|\le\opbound:=\max_i\|\opfun(\pt_i^*;\probparams_i)\|+\lipsconst(1+\stepsize\lipsconst)\iteratebound,
\]
which is the hypothesis of Lemma~\ref{lem:weight-lower-bound}.
Together with this bound and $\sum_\step D^\step<\infty$, assumptions~\ref{ass:lipschitz} and~\ref{ass:learnrate} and $\pt_i^\step\in\constr$ give the hypotheses of
Lemma~\ref{lem:residual-liminf}, so some subsequence satisfies
$\max_i\|\pt_i^{\step_j}-\lookaheadpt_i^{\step_j}\|\to0$. By boundedness, a further subsequence, still
denoted $(\step_j)$, satisfies $\predictionstack^{\step_j}\to\predictionstack^\infty$. The residual of each
problem is continuous, since $\opfun(\cdot;\probparams_i)$ is continuous and $\projconstr$ is
nonexpansive. Hence every component of $\predictionstack^\infty$ has zero residual, and
$\predictionstack^\infty\in\solprodset$. The affine space $\pt^{\step_0} + \subspace$ is closed, so $\pt^\infty \in \solprodset_\subspace$.

\emph{Convergence of the whole sequence.}
Taking $\predictionstack^*=\predictionstack^\infty$, the sequence
$\|\predictionstack^\step-\predictionstack^\infty\|_{\invntk^\step}$ converges. Along the subsequence,
$\|\predictionstack^{\step_j}-\predictionstack^\infty\|^2_{\invntk^{\step_j}}
\le\ntklower^{-1}\|\predictionstack^{\step_j}-\predictionstack^\infty\|^2\to0$, so the limit is zero.
Since $\pt^\step - \pt^\infty \in \subspace$,
$\|\predictionstack^\step-\predictionstack^\infty\|^2\le\ntkupper\|\predictionstack^\step-\predictionstack^\infty\|^2_{\invntk^\step}\to0$.
Finally, by continuity of the residual and $\residual_\stepsize(\pt_i^\infty)=0$, we obtain
$\residual_i^\step\to0$ for all $i$.
\end{proof}

\subsection{NfgTransformer hyperparameters}\label{app:zero_sum_hyperparams}
We tuned our implementation and that of \citet{liu_nfgtransformer_2024} using Weights \& Biases' hyperparameter sweep tool. We ran 100 random trials and selected the best performing hyperparameter set according to the validation NashConv, shown in \Cref{tab:zero_sum_hyperparams}. All trials were run on 64x64 games.

\begin{table}[h]
    \centering
    \caption{Tuned hyperparameters of NfgTransformer architectures.}
    \label{tab:zero_sum_hyperparams}
    \begin{tabular}{|p{4.7cm}|l|l||c|c|c|c|}
        \hline
        Model&Algorithm&Projection&Grad. clip&Warm. steps&$\learnrate$&$\stepsize$\\\hline
        \multirow{3}{4.7cm}{NfgTransformer(D=64,K=8,A=2)} &
        GD+NashConv&Softmax&0.793&680&1.28e-3&--\\
        & AmortizedEG&Sparsemax&0.125&690&7.15e-4&15.8\\
        & AmortizedEG&Softmax&0.0467&660&1.09e-3&23.4\\\hline
        \multirow{3}{4.7cm}{NfgTransformer(D=128,K=8,A=1)} &
        GD+NashConv&Softmax&0.485&1680&9.13e-4&--\\
        & AmortizedEG&Sparsemax&0.397&1780&4.87e-4&15.7\\
        & AmortizedEG&Softmax&0.231&1630&4.98e-4&20.9\\\hline
    \end{tabular}
\end{table}
\subsection{Spatial price equilibrium model architecture}\label{app:spe_model}
The backbone is a transformer model with two attention steps per layer: attention within same-side markets where tokens represent pairs of supply or demand markets, and attention across sides where tokens represent routes. The problem parameters are reinjected at each layer: each supply-market pair token gets $[\asupplypriceA, \asupplypriceb]$, each demand-market pair token gets $[\ademandpriceA, \ademandpriceb]$, and each route token gets $[\flowcosta, \aflowcostb]$, which allows us to completely encode $\probparams$.

\subsection{Spatial price equilibrium model hyperparameters}\label{app:spe_hyperparams}
We tuned both methods using Weights \& Biases' hyperparameter sweep tool. We ran 100 random trials and selected the best performing hyperparameter set according to the validation natural residual. All trials were run on $\kappa=10$, the most challenging setting.

\begin{table}[h]
    \centering
    \caption{Tuned hyperparameters for spatial price equilibrium architecture.}
    \label{tab:spe_hyperparams}
    \begin{tabular}{|l|l||c|c|c|c|}
        \hline
        Monotonicity&Algorithm&Grad. clip&Warm. steps&$\learnrate$&$\stepsize$\\\hline
        \multirow{2}{*}{Merely monotone ($\monoconst=0$)} &
        GD+$\objloss$&0.451&120&4.19e-5&--\\
        & AmortizedEG&0.349&130&9.32e-4&0.829\\\hline
    \end{tabular}
\end{table}

\subsection{Spatial price equilibrium training loss curves}
\label{app:spe_training_curves}
\begin{figure}[h]
    \centering
    \includegraphics[height=2.2in]{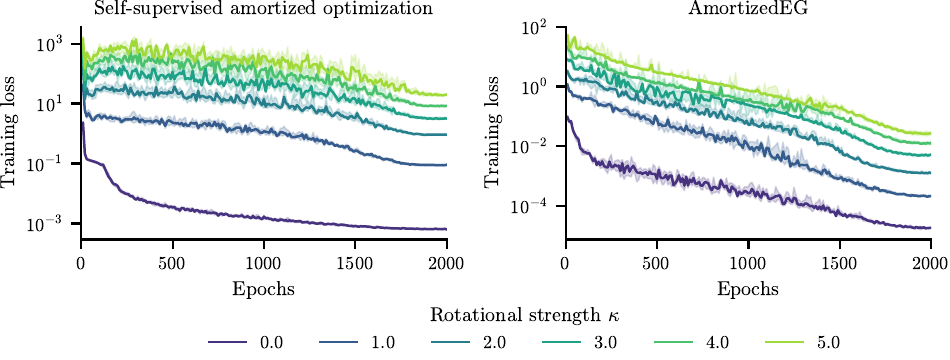}
    \caption{Training loss of self-supervised amortized optimization (left) and AmortizedEG (right) on spatial price equilibrium problems of increasing operator Jacobian rotational strength $\kappa$. The panels have independent vertical axes. Lines are the median over ten seeds, smoothed with a ten-epoch rolling median, and bands the inter-quartile range.}\label{fig:spe_train_loss_curves}
\end{figure}

\Cref{fig:spe_train_loss_curves} shows the training losses of the runs whose validation residuals are reported in \Cref{fig:spe_residual_curves}. The two methods minimize different objectives, so the losses are only comparable across $\kappa$ within a method.

\end{document}